\documentclass[conference]{IEEEtran}

\IEEEoverridecommandlockouts                              

\usepackage{hyperref}
\usepackage{url}
\usepackage{booktabs}
\usepackage{multirow}
\usepackage{amsmath,amssymb}
\usepackage{graphicx}
\usepackage{xcolor}
\usepackage[table]{xcolor}
\usepackage{framed}
\usepackage{changepage}
\usepackage{amssymb}
\usepackage{pifont}
\usepackage{amsmath}
\usepackage{cite}
\usepackage{xspace}

\usepackage{subcaption}
\usepackage[most]{tcolorbox}
 
\definecolor{critframe}{RGB}{90,90,90}
\definecolor{critback}{RGB}{246,246,246}
 
\newtcolorbox{critique}{
  enhanced, breakable=false,
  colback=critback, colframe=critframe,
  boxrule=0.4pt, arc=2pt,
  left=4pt, right=4pt, top=3pt, bottom=3pt,
  fontupper=\footnotesize,
  title={Generated critique},
  fonttitle=\footnotesize\bfseries,
  coltitle=white, colbacktitle=critframe,
  toptitle=1pt, bottomtitle=1pt
}

\usepackage{caption}
\definecolor{hypoline}{RGB}{120, 70, 180}
\definecolor{hyposhade}{RGB}{245, 240, 252}
\definecolor{softgold}{HTML}{F3EBD2}

\newenvironment{hypothesis}{%
  \MakeFramed{\advance\hsize-\width\FrameRestore}%
  \noindent\hspace{-4.55pt}%
  \begin{adjustwidth}{}{7pt}%
}
{%
  \end{adjustwidth}\endMakeFramed%
  \vspace{-6pt}%
}

\title{Learning from Failures via Privileged Self-Distillation in VLAs for Autonomous~Driving}

\newcommand{\algname}{\textsc{CritiqueWheel}\xspace}

\author{
\IEEEauthorblockN{
Milan Ganai$^1$, Brett Barkley$^2$, Katie Luo$^3$, Dragomir Anguelov$^3$, Mingxing Tan$^3$,  \\
Payam Nikdel$^3$, Kaylee Burns$^3$
}
\IEEEauthorblockA{
Waymo LLC
}
\thanks{$^1$Computer Science Department, Stanford University. Work done at Waymo.
\texttt{mganai@cs.stanford.edu}}
\thanks{$^2$Department of Electrical and Computer Engineering, University of Texas at Austin. Work done at Waymo.
\texttt{bbarkley@utexas.edu}}
\thanks{$^3$Waymo LLC.
\texttt{\{katieluo,\allowbreak dragomir,\allowbreak tanmingxing,\allowbreak payamn,\allowbreak kayl\}@waymo.com}}
}

\newcommand{\traj}{\tau}
\newcommand{\obs}{x}
\newcommand{\priv}{z}
\newcommand{\teacher}{q_{\phi}}
\newcommand{\student}{p_{\theta}}
\newcommand{\base}{p_{0}}

\begin{document}

\maketitle
\thispagestyle{empty}
\pagestyle{empty}



\begin{abstract}
Open-source vision-language-action (VLA) models for autonomous driving can make systematic errors on challenging scenarios, and additional supervised training can even exacerbate these failures. Privileged self-distillation promises to convert information available only at training time into improvements in a deployment-time policy. We introduce \algname, a critique-privileged self-distillation framework that uses explicit critiques of a model's own failures as privileged supervision for trajectory-producing VLAs. After pretraining a driving VLA, we mine poor trajectory predictions and generate textual critiques with a VLM critic that diagnose each error using the ground-truth trajectory. We use the failed trajectory and critique as privileged context for a teacher, then distill its behavior into a student that receives only standard deployment-time inputs. To prevent the teacher from over-relying on information unavailable to the student, we introduce a privileged information bottleneck that regularizes it toward the original unprivileged VLA. We find that the most accurate privileged teacher is not the best distillation target, revealing a trade-off between exploiting corrective feedback and preserving distillability. Compared with continued supervised training, standard self-distillation, and variants without informative feedback, our method substantially improves downstream driving metrics. On the WOD-E2E benchmark, \algname achieves state-of-the-art rater feedback score (RFS) compared with supervised fine-tuning  methods; on NAVSIM benchmarks, it improves pseudo-closed-loop planning across multiple VLA backbones and continues to improve over repeated cycles of failure mining, critique generation, and self-distillation. Our results demonstrate that self-distilling corrective critiques can turn privileged information available only during training into improved deployment-time policies, while showing that controlling teacher reliance on this information is important for effective transfer.

\end{abstract}

\section{Introduction}
\label{sec:intro}

Autonomous-driving systems benefit from large-scale training data, yet the scenarios that most need improvement often lie in the long tail of the driving distribution~\cite{liu2024curse,xu2026wod}. Vision-language-action (VLA) models~\cite{brohan2023rt} provide a flexible interface for learning from such data, but their remaining failures can be difficult to correct through standard supervised training alone. Simply revisiting the same trajectory targets may not provide new information about what the model misunderstood or how its prediction should change. This motivates a different question: can a model learn more effectively from its own failures if those failures are explicitly diagnosed?

\begin{figure}[t]
    \centering
    \includegraphics[width=\linewidth]{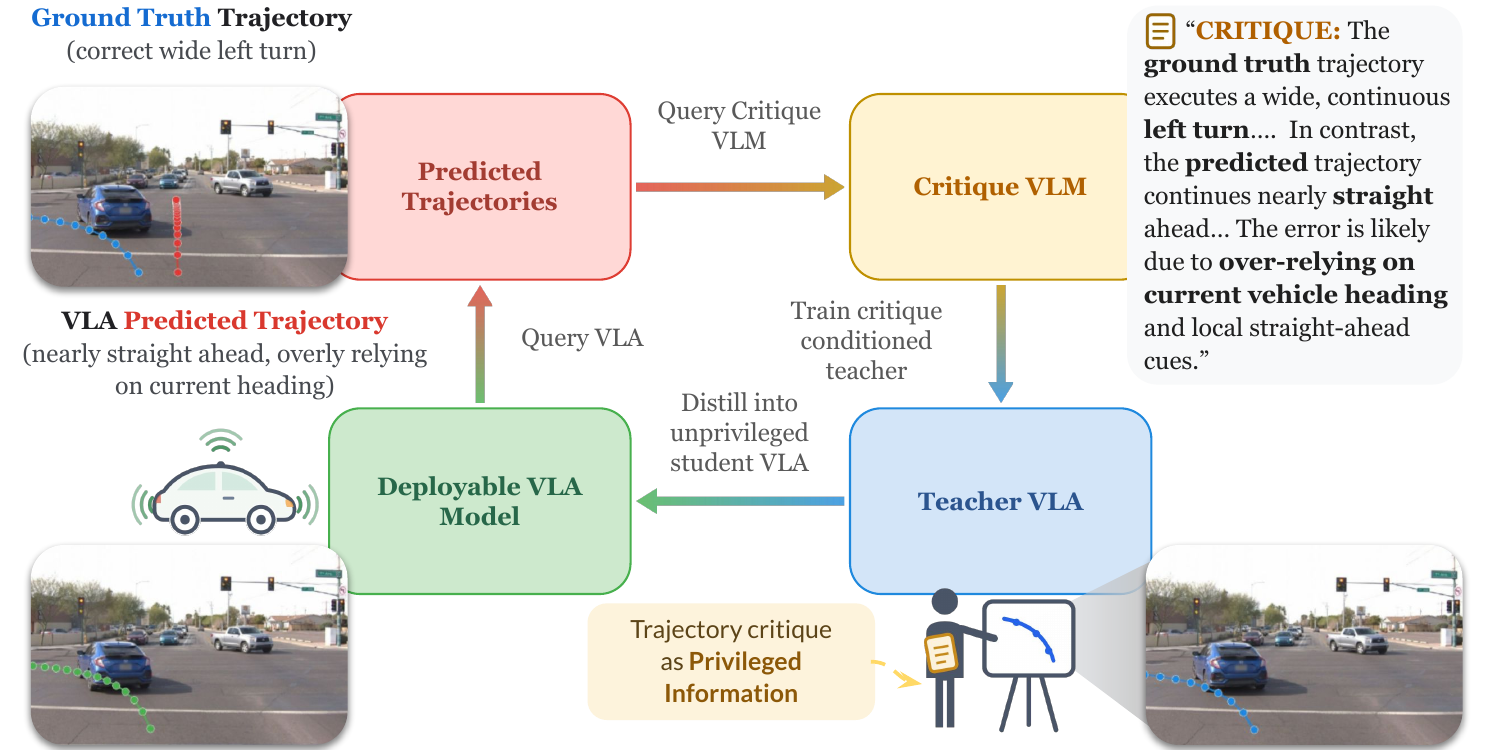}
    \caption{Overview of \algname, which turns driving failures into privileged supervision. We diagnose a VLA's trajectory failure with a ground-truth-informed textual critique, use the failure and critique as privileged context for a teacher, and distill its corrective behavior into an unprivileged VLA that requires no additional information at deployment.}
    \label{fig:hero}
\end{figure}

When a VLA fails on a training example, its failed trajectory $\hat{\traj}$ provides model-specific information about the error. Given the scene, $\hat{\traj}$, and the ground-truth trajectory $\traj^*$, a multimodal model can generate a natural-language critique that identifies the failure and how the prediction should change~\cite{luo2026unleashing}. Whereas the target trajectory specifies \emph{what} the model should predict, the critique provides additional supervision about \emph{how} its current prediction is wrong. Since generating such feedback relies on information unavailable at deployment, we treat it as privileged information~\cite{vapnik2015learning}, which is useful during training, but unavailable to the deployed policy.

We introduce \algname, a critique-privileged self-distillation framework~\cite{allen2020towards,zhao2026self} for learning from VLA trajectory failures. After pretraining a VLA, we mine trajectory failures, generate critiques, and train a same-capacity privileged teacher conditioned on the deployment-time observation together with the failed trajectory and critique. We then distill its predictive distribution into an unprivileged student that receives only standard deployment-time inputs. The pipeline is shown in Figure~\ref{fig:hero}. Crucially, this creates an information mismatch where the teacher can improve by exploiting signals the student will never observe, so maximizing privileged-teacher performance need not maximize student performance. This motivates controlling how strongly the teacher relies on privileged feedback.

To control this mismatch, we introduce a privileged information bottleneck that regularizes the teacher toward the original unprivileged VLA through a KL divergence loss~\cite{tishby2000information}. This technique enables the teacher to exploit corrective feedback while discouraging behavior that departs too far from what can be represented without privileged inputs. The resulting trade-off shows too little reliance on privilege may yield an uninformative teacher, but too much reliance may produce corrective behavior that is difficult for the student to recover. We therefore study whether privileged feedback improves learning and what makes that feedback distillable.

Beyond evaluating \algname, we systematically investigate three questions: \emph{what} information should be privileged, \emph{how} it should be used, and \emph{how strongly} the teacher should be allowed to rely on it. On WOD-E2E~\cite{xu2026wod}, we find that the gains arise specifically from semantically meaningful corrective feedback rather than privileged context in general. Moreover, the most accurate privileged teacher is not necessarily the best distillation target as student performance is maximized at an intermediate level of teacher regularization. We further study alternative distillation objectives and show that the bottleneck consistently improves transfer. On NAVSIM~\cite{dauner2024navsim}, \algname improves pseudo-closed-loop planning across multiple VLA backbones and remains effective over repeated cycles of failure mining, critique generation, and distillation.

We summarize our key contributions as follows:
\begin{itemize}
    \item \textbf{\algname: Critique-privileged self-distillation for learning from trajectory failures.}
    We introduce a same-capacity teacher--student framework that converts natural-language critiques of a VLA's own failures into training-time privileged supervision, while requiring no privileged information at deployment.

    \item \textbf{A study of privileged information and its distillability.}
    We show that stronger privileged teachers do not necessarily produce stronger unprivileged students, and introduce a KL-based information bottleneck that trades off exploiting corrective feedback against keeping the teacher's behavior recoverable from deployment-time observations.

    \item \textbf{Extensive evaluation across benchmarks, backbones, and distillation settings.}
    On WOD-E2E, we isolate the effects of critique semantics, privileged-signal choice, teacher regularization, and distillation objective, showing gains over continued supervised training and ordinary self-distillation. On NAVSIM, we demonstrate improvements across VLA backbones (Gemma-4~\cite{gemma4} and Qwen3-VL~\cite{qwen3vl}) and show \algname can be applied iteratively to mine failures and self-correct on a dataset. We present NAVSIM v1~\cite{dauner2024navsim} results in the main paper, and additional NAVSIM v2~\cite{Cao2025CORL} results in appendix.
\end{itemize}

\section{Related Work}
\label{sec:related}

\subsection{Vision-Language-Action Models for Autonomous Driving}
Recent end-to-end driving systems increasingly use multimodal foundation models to connect visual scene understanding, language-like reasoning, and trajectory or action generation~\cite{xu2026wod, zhou2026autovla, hwang2024emma}. Existing work has largely focused on improving driving VLAs through model and system design, training objectives, and reasoning or policy optimization algorithms~\cite{zhou2026opendrivevla, wang2025alpamayo, yu2026a, yang2026drivemoe}. We study a complementary question: how can feedback from a VLA's own failures be turned into a learning signal that allows continued pretraining to generalize to challenging long-tail scenarios?

\subsection{Learning from Feedback and Failures}
A growing body of work learns explicitly from policy failures, but uses failure information in different ways. Language or human feedback has been used to shape reward functions and policies in embodied settings, including robotic control and autonomous driving~\cite{yu2023language,hazra2025revolve}. ELF-VLA~\cite{luo2026unleashing} converts diagnostic feedback into improved rollouts for reinforcement learning, while R$^2$LPL~\cite{gong2026learning} retrieves corrective trajectory targets from recoverable closed-loop mistakes. In contrast, we treat failure-specific feedback as privileged information, which is available during offline training, where failed predictions and ground-truth trajectories can be inspected, but not at deployment~\cite{vapnik2015learning,lopez2015unifying}. Rather than using feedback to construct rewards or corrected targets, we use it to condition a teacher whose corrective behavior is distilled into a student with the same inference-time inputs and computational footprint as the base VLA.

\subsection{Knowledge Distillation and Privileged Information}
Knowledge distillation traditionally transfers predictive behavior from a stronger or larger teacher to a student. Past works study self-distillation~\cite{xu2024survey, zhao2026self}, on-policy distillation~\cite{agarwal2024policy}, and teachers endowed with information unavailable to the student~\cite{vapnik2015learning}. In autonomous driving, oracle- or future-aware teachers have been used to transfer trajectory knowledge~\cite{cao2026evodrivevla, chen2020learning}. Privileged-information distillation has also been studied for language model post-training and reinforcement learning~\cite{penaloza2026privileged}. In contrast, \algname studies \emph{same-capacity} privileged self-distillation for VLA pretraining/adaptation, where the privilege is a textual diagnosis of the student's own trajectory error, and explicitly investigates how limiting teacher reliance on that privilege affects transfer.

\section{Problem Setup and Background}
\label{sec:problem}

\subsection{VLA Trajectory Prediction}
Let $\obs$ denote the deployment-time driving observation, including 
surround-view camera frames around the ego vehicle, past history of waypoints, route command prompt, and velocity
and acceleration. The target $\traj^*$ is a sequence of future ego trajectory waypoints. A base VLA defines a conditional trajectory distribution
\begin{equation}
    \base(\traj\mid \obs).
\end{equation}
We denote the ordinary supervised trajectory loss by
\begin{equation}
    \mathcal{L}_{\mathrm{traj}}(p;\obs,\traj^*)
    = -\log p(\traj^*\mid \obs),
    \label{eq:traj_loss}
\end{equation}
which is the standard autoregressive token-level cross-entropy over trajectory string tokens.

\subsection{Mining Model Failures}
After initial VLA training, we evaluate the model on its training examples and obtain a predicted trajectory
\begin{equation}
    \hat{\traj}_i \sim \base(\cdot\mid \obs_i).
\end{equation}
Each example is assigned a difficulty score $\mathrm{ADE}(x_i,\traj^*_i,\hat{\traj}_i)$ using Average Displacement Error (ADE). We create a subset of training data $\mathcal{D}_{\mathrm{hard}}$ where for threshold $\gamma$
\begin{equation}
    \mathcal{D}_{\mathrm{hard}} = \{(\obs_i,\traj_i^*): \mathrm{ADE}(x_i,\traj^*_i,\hat{\traj}_i) \geq \gamma\}.
\end{equation}

This construction turns the base policy itself into a data curator: privileged training is reserved for scenarios on which the current model exhibits evidence of misunderstanding, while easy examples retain the standard supervised objective.

\subsection{Privileged Corrective Information}
For each hard example, we create privileged information
\begin{equation}
    \priv_i = (\hat{\traj}_i,c_i),
\end{equation}
where $c_i$ is a textual critique generated from the scene, the failed trajectory, and the ground truth:
\begin{equation}
    c_i = C(\obs_i,\hat{\traj}_i,\traj_i^*).
\end{equation}
The critique describes what is incorrect about the failed trajectory $\hat{\traj}$ and some intuition about why this error happened (e.g. did it miss something in the scene?). Crucially, $\priv_i$ is available only at training time. The teacher $\teacher(\traj\mid \obs,\priv)$ may condition on privilege whereas the deployed student $\student(\traj\mid \obs)$ must predict from observation and context prompt alone.

\section{Method}
\label{sec:method}

\begin{figure}[t]
    \centering
    \includegraphics[width=\linewidth]{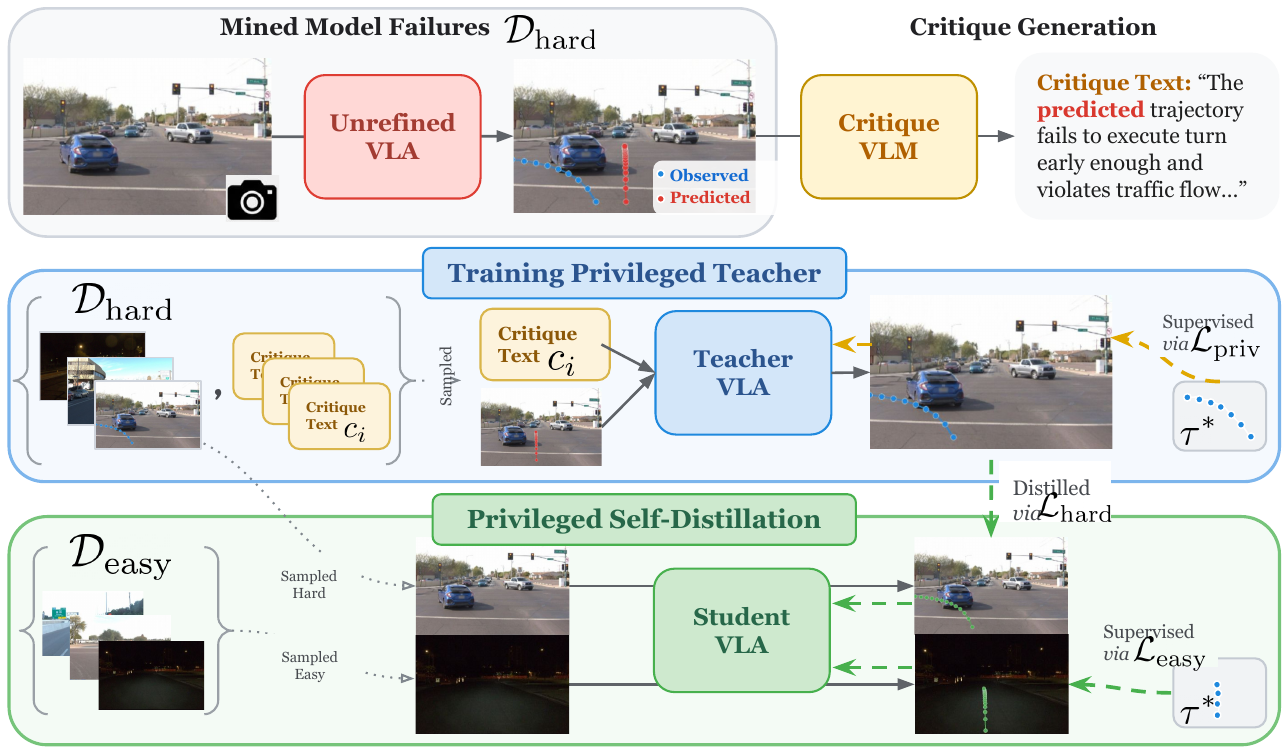}
    \caption{Overview of \algname. We identify hard examples from the base VLA's trajectory failures and generate textual critiques. A same-capacity teacher is trained using the failed trajectory and critique as privileged context, then distilled into an unprivileged student on hard examples, while easy examples retain the standard supervised objective. Privileged information is used only during training.}
    \label{fig:pipeline} 
\end{figure}

We describe \algname, our approach for converting failure-specific corrective feedback into training-time privileged supervision and transferring it back to the deployment-time policy.

\subsection{Overview}
Figure~\ref{fig:pipeline} summarizes the \algname pipeline. The base VLA first generates a trajectory on each training example. Difficult failures are paired with textual critiques. We use the failed trajectory and critique as privileged context to train a same-capacity teacher, then distill its trajectory distribution into an unprivileged student on hard examples while retaining ordinary supervised training on easy examples.

\subsection{Critique Generation}
For each $(\obs_i,\hat{\traj}_i,\traj_i^*)\in\mathcal{D}_{\mathrm{hard}}$, we prompt the same base VLM as was used for VLA training to produce a critique $c_i$. The prompt asks the model to identify the primary trajectory error, relate it to relevant scene context, and explain the intuition behind the correction. The trajectories are provided to the model by overlaying 2D projections onto the image. We intentionally use the critique as explanatory context rather than as a replacement target and we ablate whether gains arise from (i) the model's failed trajectory, (ii) additional text, or (iii) semantically meaningful corrective feedback.

\subsection{Training the Privileged Teacher}
The privileged teacher is initialized from the base VLA and receives $(\obs,\hat{\traj},c)$ as input on hard examples. Without additional regularization, we train it with
\begin{equation}
    \mathcal{L}_{\mathrm{priv}}(\phi)
    = -\mathbb{E}_{(\obs,\traj^*,\priv)\sim\mathcal{D}_{\mathrm{hard}}}
    \left[
        \log \teacher(\traj^*\mid \obs,\priv)
    \right].
    \label{eq:priv_teacher}
\end{equation}
Teacher and student use the same model capacity; the teacher's advantage comes exclusively from its training-time conditioning information.

\subsection{Bottlenecking Privileged Information}
\label{sec:bottleneck}
A privileged teacher faces an asymmetric prediction problem: it can exploit the failed trajectory and critique, but the student will never observe these variables. Consequently, a teacher can become highly accurate while relying on behavior that is difficult for an unprivileged student to reproduce. We therefore seek a teacher that is not merely strong, but \emph{distillable}.

We regularize the privileged teacher $q_{\phi}$ toward the original base policy $p_0$ with a simple KL divergence loss:
\begin{equation}
    \mathcal{L}_{T}^{\mathrm{PB}}
    = \mathcal{L}_{\mathrm{priv}}
    + \beta\,
    \mathbb{E}_{\mathcal{D}_{\mathrm{hard}}}
    \left[
    D_{\mathrm{KL}}\!\left(
        \teacher(\cdot\mid\obs,\priv)
        \,\Vert\,
        \base(\cdot\mid\obs)
    \right)
    \right],
    \label{eq:priv_bottleneck}
\end{equation}
where $\beta$ controls how strongly the teacher may depart from the unprivileged policy. When $\beta=0$, the teacher may exploit privilege without constraint. As $\beta$ grows, the teacher is increasingly encouraged to express corrective behavior in a distribution compatible with what the base VLA can represent from $\obs$ alone.

\begin{figure*}[t]
    \centering
    \includegraphics[width=\textwidth]{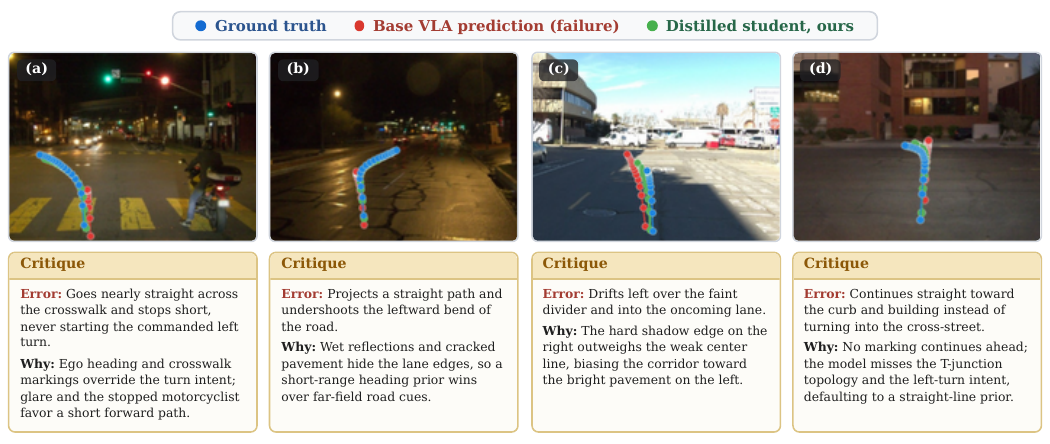}
    \vspace{-10pt}
    \caption{Qualitative failure corrections on WOD-E2E. Each panel shows the ground-truth trajectory, the base VLA's failed prediction, and the trajectory of the unprivileged student distilled from the critique-conditioned privileged teacher, together with a summary of the generated critique used as teacher-only context. The student receives no critique at inference.}
    \label{fig:qualitative}
\vspace{-10pt}
\end{figure*}

Our hypothesis is that there is a transfer tradeoff: too little use of privilege yields an uninformative teacher, whereas excessive reliance on privilege creates teacher behavior that is difficult to transfer. Section~\ref{sec:bottleneck_analysis} tests this hypothesis by jointly measuring privileged-teacher quality, teacher--base divergence, and final student quality across a sweep of $\beta$.

\subsection{Privileged Self-Distillation}
We distill the teacher on hard examples into a student that only observes $\obs$. Let $T$ denote the distillation temperature. The hard-example objective is
\begin{equation}
    \mathcal{L}_{\mathrm{hard}}(\theta)
    = \sum_{t=1}^{H} D_{\mathrm{KL}}\!\left(
        q_{\phi,T}(\cdot\mid\obs,\priv, \tau^*_{<t})
        \,\Vert\,
        p_{\theta,T}(\cdot\mid\obs, \tau^*_{<t})
    \right),
    \label{eq:student_hard_gt}
\end{equation}
where H is the token length of the trajectory. This loss aims to transfer the token logits of the teacher on ground truth trajectory to the student. On easy examples, we use ordinary supervised training,
\begin{equation}
    \mathcal{L}_{\mathrm{easy}}(\theta)
    = \mathcal{L}_{\mathrm{traj}}(\student;\obs,\traj^*).
    \label{eq:student_easy}
\end{equation}

The complete student objective is
\begin{equation}
    \mathcal{L}_{S}
    = \mathbb{E}_{\mathcal{D}_{\mathrm{easy}}}[\mathcal{L}_{\mathrm{easy}}]
    + \alpha\,\mathbb{E}_{\mathcal{D}_{\mathrm{hard}}}[\mathcal{L}_{\mathrm{hard}}],
    \label{eq:student_total}
\end{equation}
where $\alpha$ controls the relative contribution of hard examples.

\section{Experiments}
\label{sec:experiments}

We evaluate \algname on WOD-E2E~\cite{xu2026wod} and NAVSIM~\cite{dauner2024navsim}. We first test whether failure-specific corrective supervision improves over continued supervised training, then study how critiques should be used, which privileged signals matter, and how teacher dependence on privileged context affects transfer. We further evaluate alternative distillation objectives, cross-benchmark and cross-backbone transfer, and iterative failure learning.

\subsection{Experimental Setup}

\paragraph{Dataset}
We evaluate on the WOD-E2E~\cite{xu2026wod} benchmark and NAVSIM~\cite{dauner2024navsim}.  On WOD-E2E, we hold out a fixed 10\% random subset of the training set for validation, training on the remaining 90\%. The VLA receives surround-view camera frames, past ego waypoints, route-command context, velocity/speed, and acceleration, and predicts future trajectory waypoints.

\paragraph{Model}
On WOD-E2E, the base policy is a 2B-parameter Gemma-4 VLM adapted into a driving VLA. On NAVSIM, we train Qwen3-VL-2B-Instruct and Gemma-4-E2B-Instruct VLAs on \texttt{navtrain}. In all experiments, teacher and student use the same backbone and parameter count as the base VLA; the teacher differs only in its additional training-time context. 

\paragraph{Failure curation}
We roll out the base VLA on the training set and define hard examples as those whose ADE exceeds threshold $\gamma$, which we set to the training dataset's mean ADE. Privileged self-distillation is applied only to this subset; easy examples retain the standard supervised objective. 

\paragraph{Critiques}
For each hard example, we generate a textual critique from the scene, failed trajectory $\hat{\tau}$, and ground-truth trajectory $\tau^\ast$. The trajectories are projected onto the image, and the model is prompted to identify the main error, relevant scene evidence, and the intended correction. We query the base VLM used to train the VLA (i.e. Qwen3-VL-2B-Instruct and Gemma-4-E2B-Instruct) to generate the critiques.

\paragraph{Metrics}
On WOD-E2E, we report ADE (mean waypoint error over the trajectory), FDE (error at the final waypoint), and RFS (a rater-based measure of overall driving quality); lower is better for ADE/FDE and higher is better for RFS~\cite{xu2026wod}. On NAVSIM, agents commit to a 4\,s trajectory that is unrolled in a BEV simulation to yield the aggregate PDM Score (PDMS): the no at-fault collision (NC) and drivable area compliance (DAC) penalties multiplied by a weighted average of ego progress (EP), time-to-collision (TTC), and comfort (C), with driving direction compliance (DDC) as an additional penalty~\cite{dauner2024navsim}. All NAVSIM metrics are percentages and higher is better.

\paragraph{Baselines}
We compare against the pretrained VLA, continued SFT, inference-time critique reasoning, unprivileged self-distillation, privileged teachers with alternative side information, and our method with and without the information bottleneck. In the critique-reasoning baseline, the model is trained on hard examples to autoregressively generate a critique followed by the target trajectory, and performs the same critique-then-trajectory generation at inference time. This evaluates explicit test-time reasoning against using critique only as privileged teacher supervision. Alternative privileged inputs include the failed trajectory alone and a future-trajectory description.

\subsection{Beyond Continued Training by Learning from Critiques}
In this section, we show that our privileged distillation objective enables more effective scaling of training-time compute. Whereas optimizing the standard supervised trajectory objective quickly overfits, training against privileged distillation targets continues to improve held-out performance.

\begin{hypothesis}
\textbf{Q1} Can distillation enable us to train for longer without overfitting?
\end{hypothesis}

\label{sec:overtrain}
Figure~\ref{fig:overtrain} shows that held-out ADE degrades as continued training optimization continues past epoch 1. We therefore select the strongest continued-SFT checkpoint for comparison rather than comparing against an arbitrarily overtrained model.

This result motivates separating additional optimization from additional supervision. The hard examples used by \algname are not unseen to the base model: ordinary SFT continues to expose the model to the same trajectory targets, yet does not reliably repair the corresponding held-out behavior. The subsequent experiments test whether failure-specific corrective information provides a more useful learning signal than simply revisiting the target trajectory.

\begin{figure}[t]
    \centering
    \includegraphics[width=\linewidth]{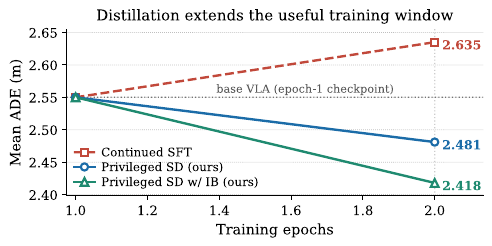}
    \caption{Continued SFT degrades ADE, whereas the same additional compute spent on privileged self-distillation improves performance, especially with the information bottleneck. Distillation runs are evaluated at the compute-matched endpoint; connecting segments are for reference.}
    \label{fig:overtrain}
\end{figure}

\begin{hypothesis}
\textbf{Q2} How should corrective critiques be incorporated?
\end{hypothesis}
\label{sec:main_results}

Table~\ref{tab:main} compares different ways of using corrective information on WOD-E2E. Continued SFT does not improve over the pretrained base, and directly reasoning about the critique yields only a modest change. In contrast, \algname uses the failed trajectory and critique as privileged teacher context and distills the teacher into an unprivileged student, improving all evaluation metrics. The strongest results are obtained when the privileged teacher is additionally regularized by the information bottleneck.

The comparison isolates two roles for critique. First, critique is more useful as teacher-only supervision than as an additional reasoning prompt for the deployed policy. Second, the best student is not obtained by allowing the privileged teacher to use its extra information without constraint. Together, these results support the central design of \algname: use critique to construct a corrective teacher during training, then explicitly control how far that teacher may move from behavior that can be represented from deployment-time observations alone.

\begin{table}[t]
\caption{Results on WOD-E2E test set. Privileged self-distillation (SD) uses failed trajectories and textual critiques only during training, optionally with an information bottleneck (IB); the deployed student receives the same inputs as the base VLA.}
\vspace{-10pt}
\label{tab:main}
\begin{center}
\begin{tabular}{lcc}
\toprule
Method & ADE $\downarrow$ & RFS $\uparrow$ \\
\midrule
HMVLM~\cite{wang2025hmvlm} & 3.07m & 7.74 \\
AutoVLA~\cite{zhou2026autovla} & 2.96m & 7.56 \\
Poutine~\cite{rowe2025poutine} & 2.74m & 7.99 \\
Qwen-Driving-1.0 reasoning~\cite{zhou2026qwen} & 2.65m & 7.78 \\
Qwen-Driving-1.0 RL~\cite{zhou2026qwen} & 2.67m & 7.91 \\
MindVLA-U1~\cite{huang2026mindvla} & 2.67m & 7.77 \\
MindVLA-U1 RL~\cite{huang2026mindvla} & 2.66m & 7.87 \\
Gemma-4 VL 2B VLA & 2.55m & 7.97 \\
\midrule
Continued SFT (compute matched) & 2.64m & 7.92 \\
Reasoning about Critique & 2.52m & 7.97 \\
Privileged SD (ours) & 2.48m & 7.99 \\
Privileged SD w/IB (ours) & \textbf{2.42m} & \textbf{8.11} \\
\bottomrule
\end{tabular}
\end{center}
\end{table}

\subsection{Investigating How to Train Teacher Model}

\begin{hypothesis}
\textbf{Q3} What critique information matters?
\end{hypothesis}

\label{sec:critique_ablation}
We next ask whether the gains arise from semantically corrective feedback or simply from providing the teacher with extra conditioning information. Table~\ref{tab:feedback_ablation} compares unprivileged self-distillation against teachers conditioned on the failed trajectory, a description of the future trajectory, or the failed trajectory together with a corrective critique.

Providing the failed trajectory alone or a future-trajectory description yields modest improvements over unprivileged self-distillation, suggesting that additional trajectory information can benefit transfer. However, combining the failed trajectory with a corrective critique produces larger gains. This suggests that the benefit extends beyond simply providing privileged trajectory information since feedback that explicitly relates the model's specific error to the intended correction provides a more effective distillation signal. This ablation demonstrates that failure-specific corrective feedback is more useful than the alternative privileged information considered here.

\begin{table}[t]
\centering
\caption{Ablation of privileged information on the WOD-E2E validation set. Privileged teachers are trained with Eq.~\ref{eq:priv_bottleneck} ($\beta=10$) and vary only in their teacher-side conditioning context.}
\label{tab:feedback_ablation}
\begin{tabular}{lccc}
\toprule
Teacher privilege & ADE $\downarrow$ & FDE $\downarrow$ & RFS $\uparrow$ \\
\midrule
Unprivileged self-distillation & 3.08m & 7.72m & 7.96 \\ 
Failed trajectory & 3.03m & 7.61m & 7.98 \\ 
Future-trajectory description & 3.05m & 7.63m & 8.00 \\ 
\textbf{Failed trajectory + critique} & \textbf{2.95m} & \textbf{7.38m} & \textbf{8.06} \\ 
\bottomrule
\end{tabular}
\end{table}

\begin{hypothesis}
\textbf{Q4} What makes a privileged teacher distillable?
\end{hypothesis}

\label{sec:bottleneck_analysis}
A privileged teacher can exploit information that the student will never observe, so teacher accuracy and student transfer need not have the same optimum. We study this mismatch by sweeping the bottleneck weight $\beta$ in Eq.~\ref{eq:priv_bottleneck} and measuring both privileged-teacher ADE and the ADE of the resulting unprivileged student.

\begin{figure}[t]
    \centering
    \includegraphics[width=\linewidth]{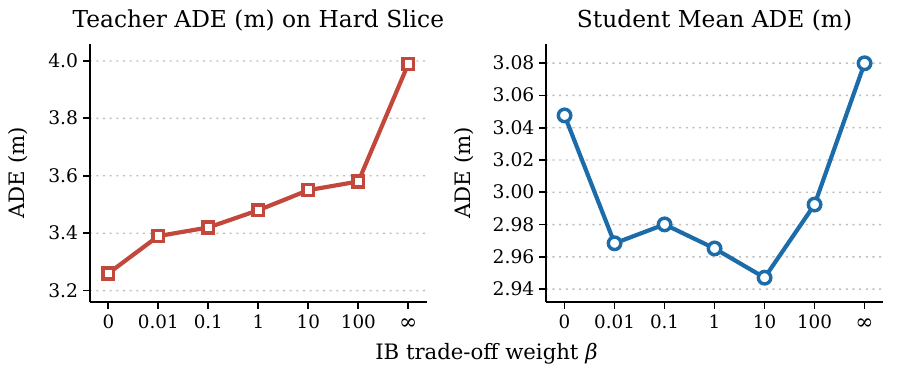}
    \vspace{-20pt}
    \caption{Naively maximizing privileged teacher accuracy can degrade unprivileged student performance (WOD-E2E val). There is an intermediate information bottleneck weight, optimally balancing the transfer of corrective feedback while preventing the teacher from over-relying on privileged data unavailable at deployment.}
    \label{fig:bottleneck}
\end{figure}

Figure~\ref{fig:bottleneck} reveals opposing trends. As the bottleneck is relaxed, the privileged teacher becomes increasingly strong on the hard slice, but the distilled student does not improve monotonically with it. Instead, student performance is best at an intermediate bottleneck strength, while both stronger and weaker constraints transfer less effectively. We find empirically that simply optimizing only the privileged teacher can select a worse target for downstream transfer. This provides direct evidence that in our setting, the role of the bottleneck is not in maximizing teacher accuracy, but regulating how much the teacher can rely on information unavailable to the student.

\begin{table}[t]
\centering
\vspace{-5pt}
\caption{Distillation ablation on the held-out WOD-E2E validation set ($N=479$). KD distills on training trajectories; OPSD distills on student-sampled trajectories. We vary teacher information bottlenecking (IB, $\beta=10$) and KL divergence direction.}
\label{tab:val_distill_ablation}
\begin{tabular}{cccccc}
\toprule
IB & Distill Alg. & Div. & ADE $\downarrow$ & FDE $\downarrow$ & RFS $\uparrow$ \\
\midrule
\rowcolor{softgold}
\ding{55} & KD   & Fwd KL & 3.05m & 7.63m & 8.00 \\
\ding{55} & KD   & Rev KL & 3.00m    & 7.51m    & 8.00   \\
\rowcolor{softgold}
\ding{55} & OPSD & Fwd KL & 3.01m & 7.56m & 7.99 \\
\ding{55} & OPSD & Rev KL & 2.99m & 7.57m & 7.97 \\
\midrule
\rowcolor{softgold}
\ding{51} & KD   & Fwd KL & \textbf{2.95m} & \textbf{7.38m} & \textbf{8.06} \\
\ding{51} & KD   & Rev KL & 3.00m & 7.48m & 8.01 \\
\rowcolor{softgold}
\ding{51} & OPSD & Fwd KL & 3.03m & 7.64m & 7.99 \\
\ding{51} & OPSD & Rev KL & 3.04m & 7.67m & 7.99 \\
\bottomrule
\end{tabular}
\vspace{-5pt}
\end{table}

\subsection{Investigating Distillation Algorithms}

\begin{hypothesis}
\textbf{Q5} What is the effect of the distillation algorithm on performance?
\end{hypothesis}

\label{sec:distill_ablation}
Table~\ref{tab:val_distill_ablation} tests whether the observed gains depend on a particular distillation formulation. We compare standard knowledge distillation (KD), which evaluates teacher and student logits on training trajectories, with on-policy self-distillation (OPSD)~\cite{zhao2026self}, which evaluates them along student-sampled trajectories. For each, we evaluate forward and reverse KL, with and without information bottlenecking of the teacher.

The main pattern we observe is that forward KL generally outperforms reverse KL, particularly for standard knowledge distillation (KD). Information bottlenecking consistently preserves or improves RFS across all four objective variants, but its effect on displacement errors depends on the distillation regime. For KD, bottlenecking preserves or improves ADE and improves FDE under either KL direction. Among all configurations, bottlenecked forward-KL KD achieves the best overall performance. We therefore use forward-KL KD as the default configuration.

\begin{table}[t]
\caption{NAVSIM results across prior methods and Qwen and Gemma VLM backbones. Pretraining Qwen3 VL 2B and Gemma-4 VL 2B on NAVSIM training data are included as baselines. PDMS results for our method are bolded.}
\label{tab:navsim}
\centering
\footnotesize
\setlength{\tabcolsep}{2.6pt}
\renewcommand{\arraystretch}{0.95}
\begin{tabular}{lccccc>{\columncolor{teal!10}}c}
\toprule
Method 
& NC $\uparrow$
& DAC $\uparrow$
& TTC $\uparrow$
& C $\uparrow$
& EP $\uparrow$
& PDMS $\uparrow$ \\
\midrule

TransFuser~\cite{chitta2022transfuser}
& 97.7 & 92.8 & 92.8 & 100.0 & 79.2 & 84.0 \\
DRAMA~\cite{yuan2024drama}
& 98.0 & 93.1 & 94.8 & 100.0 & 80.1 & 85.5 \\
Hydra-MDP~\cite{li2024hydra}
& 98.3 & 96.0 & 94.6 & 100.0 & 78.7 & 86.5 \\
DiffusionDrive~\cite{liao2025diffusiondrive}
& 98.2 & 96.2 & 94.7 & 100.0 & 82.2 & 88.1 \\
Epona~\cite{zhang2025epona}
& 97.9 & 95.1 & 93.8 & 99.9 & 80.4 & 86.2 \\
ReCogDrive~\cite{li2026recogdrive}
& 98.3 & 95.1 & 94.3 & 100.0 & 81.1 & 86.8 \\
AutoVLA~\cite{zhou2026autovla}
& 96.9 & 92.4 & 88.1 & 99.9 & 75.8 & 80.5 \\
SpanVLA~\cite{zhou2026spanvla}
& 97.5 & 90.8 & 93.7 & 99.5 & 76.9 & 82.1 \\
Qwen3 VL 2B VLA
& 98.6 & 94.4 & 95.2 & 100.0 & 79.3 & 86.1 \\
Gemma-4 VL 2B VLA
& 98.1 & 93.3 & 93.5 & 100.0 & 78.9 & 84.6 \\

\midrule
\multicolumn{7}{l}{\emph{Qwen3-VL-2B-Instruct}} \\

Continued SFT
& 98.6 & 94.7 & 95.4 & 100.0 & 79.9 & 86.6 \\
Privileged SD
& 98.3 & 95.2 & 94.8 & 100.0 & 80.6 & 86.8 \\
Privileged SD w/IB
& 98.8 & 95.2 & 95.8 & 100.0 & 80.0 & \textbf{87.0} \\

\midrule
\multicolumn{7}{l}{\emph{Gemma-4-E2B-Instruct}} \\

Continued SFT
& 98.2 & 93.6 & 93.9 & 100.0 & 78.8 & 84.9 \\
Privileged SD
& 98.4 & 94.3 & 94.4 & 100.0 & 79.6 & 85.8 \\
Privileged SD w/IB
& 98.4 & 95.0 & 94.4 & 100.0 & 80.9 & \textbf{86.7} \\

\bottomrule
\end{tabular}
\vspace{10pt}
\end{table}

For completeness, on-policy self-distillation uses
\begin{equation}
\begin{aligned}
\mathcal{L}^{\mathrm{OP}}_{\mathrm{hard}}(\theta)
&= \mathbb{E}_{\hat{\tau}\sim p_\theta(\cdot\mid\obs)}
\Bigg[
\sum_{t=1}^{H}
D_{\mathrm{KL}}\Big(
\\[-2pt]
&\qquad
q_{\phi,T}(\cdot\mid\obs,\priv,\hat{\tau}_{<t})
\,\Vert\,
p_{\theta,T}(\cdot\mid\obs,\hat{\tau}_{<t})
\Big)
\Bigg].
\end{aligned}
\label{eq:student_on_policy}
\end{equation}

\begin{figure*}[t]
    \centering
    \includegraphics[width=\textwidth]{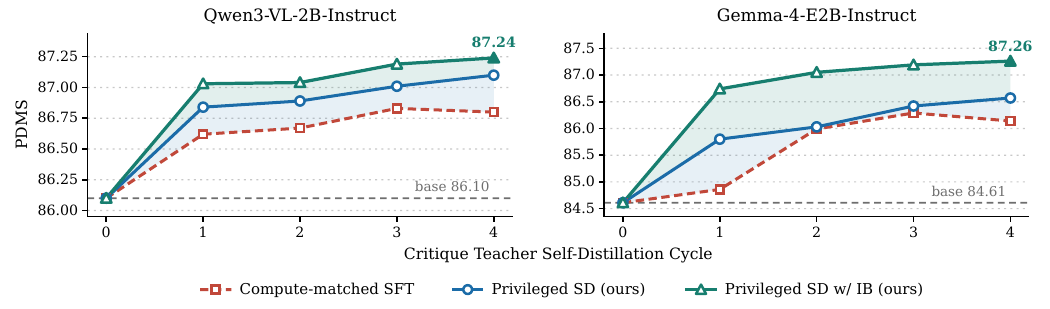}
    \caption{Iterative failure learning on NAVSIM. Each cycle uses the previous student as the new base VLA, mines its failures, generates critiques, trains a critique-conditioned privileged teacher, and distills back into an unprivileged student. Compute-matched SFT receives, per cycle, the same optimization compute as the combined privileged-teacher and student training used by our method.}
    \label{fig:cycles}
\vspace{-5pt}
\end{figure*}

\subsection{Evaluation on NAVSIM}

\begin{hypothesis}
\textbf{Q6} Does our method transfer to (pseudo) closed-loop evaluation?
\end{hypothesis}

\label{sec:navsim}
We additionally evaluate \algname on NAVSIM (v1~\cite{dauner2024navsim} results presented in this section, v2~\cite{Cao2025CORL} in appendix). To test whether the effect is specific to the WOD-E2E setup or to a single vision-language backbone, we train both Qwen3-VL-2B-Instruct and Gemma-4-E2B-Instruct VLAs and apply the same privileged self-distillation procedure.

Table~\ref{tab:navsim} shows that critique-privileged self-distillation improves pseudo-closed-loop planning across both VLA backbones. While continued SFT yields only modest gains, privileged distillation achieves stronger improvements, suggesting that corrective feedback provides useful supervision beyond additional optimization on the same trajectory targets. Incorporating the information bottleneck further improves PDMS for both backbones, consistent with our WOD-E2E finding that the most effective teacher is not necessarily the one that relies most heavily on privileged information. These results suggest that controlling the teacher's reliance on privileged feedback remains important when transferring corrective behavior to downstream planning.

\begin{hypothesis}
\textbf{Q7} Can failure distillation improve iteratively?
\end{hypothesis}

\label{sec:cycles}
Because the distilled student has the same deployment-time interface as the original VLA, the procedure can be applied again to the student's remaining failures. We therefore run four successive cycles of VLA evaluation and failure mining, critique generation, critique-conditioned teacher training, and student distillation. At the end of each cycle, the newly distilled student becomes the base VLA for the next cycle. We compare against continued SFT under a matched optimization budget: at each cycle, the SFT baseline receives training compute equal to the combined compute used to train the privileged teacher and the student in \algname.

Figure~\ref{fig:cycles} shows that repeated application of \algname continues to improve PDMS over multiple cycles for both Qwen and Gemma backbones. The largest gains occur early, while later cycles provide smaller but generally continued improvements, suggesting diminishing returns rather than immediate saturation. The compute-matched SFT baseline also improves, but it plateaus earlier and remains below privileged self-distillation. Bottlenecked privileged self-distillation is strongest across the sequence, which is consistent with the single-cycle experiments and indicates that the bottleneck remains useful as the underlying student improves. Ultimately, we observe that \algname can be reapplied iteratively to newly exposed failures.

\section{Discussion and Conclusion}
\label{sec:discussion_conclusion}

We introduced \algname, a critique-privileged self-distillation framework for learning from VLA trajectory failures, using natural-language critiques of a model's own errors as teacher-only supervision and distilling the resulting corrective behavior into a same-capacity student that requires no privileged context at inference. Across WOD-E2E and NAVSIM, \algname improves over continued training and ordinary self-distillation, and can be applied iteratively as new failures are exposed. A key finding is that the strongest privileged teacher is not necessarily the best distillation target. Rather, effective transfer depends on whether the teacher's improvement can be expressed using information available to the student at deployment. Regularizing the teacher through a privileged information bottleneck provides a simple mechanism to improve downstream transfer, suggesting that the central challenge is not merely extracting more information from privileged feedback, but shaping it into behavior that remains recoverable from deployment-time observations.

The privilege bottleneck is an empirical mechanism rather than a formal characterization of distillability, motivating more direct measures of teacher dependence on privileged context and studies of whether such measures predict transfer across architectures, datasets, and domains. Critiques rely on ground-truth trajectories and should therefore be viewed as offline training supervision rather than a deployable safety signal, while failure mining depends on the current base policy and hard-example criterion. Although our iterative experiments re-identify failures over several cycles, online re-mining and longer-horizon behavior remain open extensions. Improvements on open-loop and pseudo-closed-loop benchmarks do not establish real-world driving safety, robustness under distribution shift, or deployment readiness. \algname should complement closed-loop validation, runtime safety systems, and human oversight.

\section{Acknowledgments}
\label{sec:acknowledgments}

We thank Linn Bieske, Benjamin Sapp, Vincent Vanhoucke, Sharan Narang, Congcong Li, and the Waymo AI Foundations team for valuable feedback on the draft.

\bibliographystyle{IEEEtran}
\bibliography{ref}

\clearpage
\setcounter{page}{1}
\appendix

\subsection{Deriving Information Bottleneck Objective}\label{app:privileged_ib}

We derive the privileged information bottleneck used in \algname under the Learning Using Privileged Information (LUPI) setting~\cite{vapnik2015learning, tishby2000information}. The teacher observes both the deployment-time input $x$ and privileged information $z$, while the student observes only $x$.

Recall the privileged teacher's supervised objective from Eq.~\ref{eq:priv_teacher}:
\begin{equation}
\mathcal{L}_{\mathrm{priv}}(\phi)
=
-\mathbb{E}_{(x,\tau^*,z)\sim\mathcal{D}_{\mathrm{hard}}}
\left[
\log q_\phi(\tau^*\mid x,z)
\right].
\end{equation}

To limit the teacher's reliance on information unavailable to the student, we introduce a constraint on the conditional mutual information between the teacher's predictions and privileged information:
\begin{equation}
\begin{aligned}
\min_\phi \quad
& \mathcal{L}_{\mathrm{priv}}(\phi) \\
\text{s.t.}\quad
& I_\phi(\widetilde{T};Z\mid X)\leq\epsilon,
\end{aligned}
\label{eq:ib_constraint}
\end{equation}
where $\widetilde{T}\sim q_\phi(\cdot\mid X,Z)$ denotes a trajectory sampled from the teacher.
The conditional mutual information $I_\phi(\widetilde{T};Z\mid X)$ measures the dependence of teacher predictions on privileged information beyond the deployment-time observation.

Conditional mutual information can be expressed as
\begin{equation}
\begin{aligned}
I_\phi(\widetilde{T};Z\mid X)
=
\mathbb{E}_{x,z}
\Big[
D_{\mathrm{KL}}\big(
q_\phi(\cdot\mid x,z)
\|
\bar q_\phi(\cdot\mid x)
\big)
\Big],
\end{aligned}
\label{eq:conditional_mi}
\end{equation}
where
\begin{equation}
\bar q_\phi(\tau\mid x)
=
\mathbb{E}_{z\mid x}
\left[
q_\phi(\tau\mid x,z)
\right]
\label{eq:marginal_teacher}
\end{equation}
is the teacher's predictive distribution marginalized over privileged information.

Computing this marginal directly requires integrating over the privileged information distribution~\cite{alemi2017deep}. Instead, we introduce the original unprivileged policy $p_0(\tau\mid x)$ as a reference distribution.

Taking expectations yields the KL decomposition
\begin{equation}
\begin{aligned}
&\mathbb{E}_{x,z}
\Big[
D_{\mathrm{KL}}\big(
q_\phi(\cdot\mid x,z)
\|
p_0(\cdot\mid x)
\big)
\Big]\\
&\quad=
I_\phi(\widetilde{T};Z\mid X)\\
&\qquad+
\mathbb{E}_x
\Big[
D_{\mathrm{KL}}\big(
\bar q_\phi(\cdot\mid x)
\|
p_0(\cdot\mid x)
\big)
\Big].
\end{aligned}
\label{eq:kl_decomposition}
\end{equation}

Since KL divergence is nonnegative, we have
\begin{equation}
\begin{aligned}
I_\phi(\widetilde{T};Z\mid X)
\leq
\mathbb{E}_{x,z}
\Big[
D_{\mathrm{KL}}\big(
q_\phi(\cdot\mid x,z)
\|
p_0(\cdot\mid x)
\big)
\Big].
\end{aligned}
\label{eq:mi_upper_bound}
\end{equation}

Thus, the KL divergence between the privileged teacher and the original unprivileged policy provides an upper bound on the conditional mutual information.

We replace the information constraint in
Eq.~\eqref{eq:ib_constraint} with the sufficient
upper-bound constraint
\begin{equation}
\begin{aligned}
\mathbb{E}_{x,z}
\Big[
D_{\mathrm{KL}}\big(
q_\phi(\cdot\mid x,z)
\|
p_0(\cdot\mid x)
\big)
\Big]
\leq \epsilon.
\end{aligned}
\end{equation}

Applying a Lagrangian relaxation with multiplier
$\beta\geq 0$, and dropping the constant
$-\beta\epsilon$, gives
\begin{equation}
\begin{aligned}
\mathcal{L}_T^{\mathrm{PB}}
&=
\mathcal{L}_{\mathrm{priv}}+
\beta\,
\mathbb{E}_{\mathcal{D}_{\mathrm{hard}}}
\Big[
D_{\mathrm{KL}}\big(
q_\phi(\cdot\mid x,z)
\|
p_0(\cdot\mid x)
\big)
\Big],
\end{aligned}
\label{eq:derived_pb}
\end{equation}
the privileged information bottleneck objective in Eq.~\ref{eq:priv_bottleneck}. The coefficient $\beta$ controls the trade-off between exploiting corrective privileged feedback and restricting the teacher's divergence from the original unprivileged policy.

The decomposition in Eq.~\eqref{eq:kl_decomposition} shows that our regularizer simultaneously penalizes the teacher's conditional dependence on privileged information and its marginal deviation from the original unprivileged policy. Consequently, the bottleneck discourages excessive reliance on training-only critiques while anchoring the teacher to a reference policy that does not require privileged inputs. This provides an information-theoretic motivation for controlling teacher reliance on privileged feedback before distillation.

\subsection{Visualization of the Critiques}
\label{app:critique_vis}
\begin{figure*}[t]
  \centering
  \includegraphics[width=\textwidth]{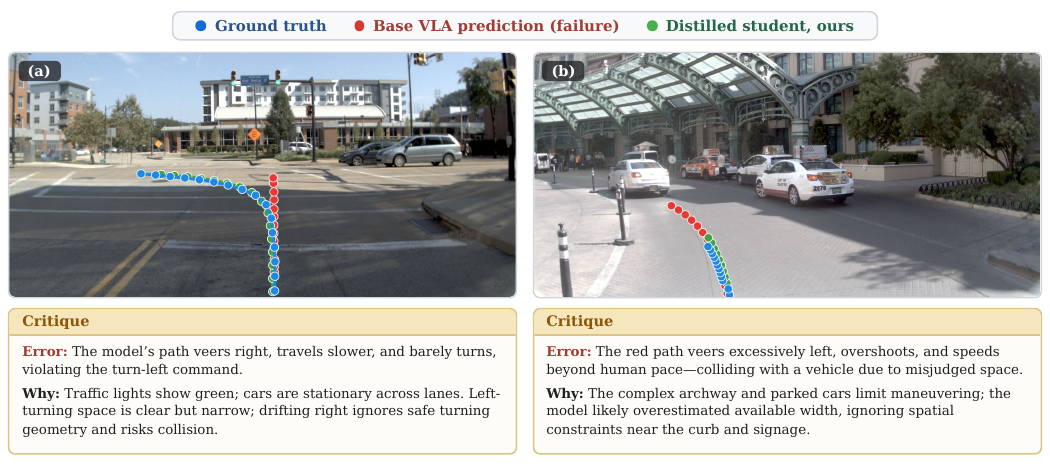}
  \caption{Qualitative examples from navtrain of critique-corrected student generated by Qwen3-VL-4B-Instruct on NAVSIM v2.
    \textcolor{green!60!black}{Green}: ground truth;
    \textcolor{red}{Red}: base VLA before feedback;
    \textcolor{cyan!80!black}{Blue}: ours (critique-corrected).
    Boxes show generated critique that conditions the teacher. In (a), the critique explains the issue and how the red path's drifting right is problematic as opposed to turning left. In (b), the critique describes the errors of the red path in overshooting and identifies potential for collision (this is likely with the white taxi on the right that is attempting to merge in front).}
  \label{fig:critique}
\end{figure*}

Figure~\ref{fig:critique} presents qualitative examples of the generated critiques and the resulting trajectory corrections on NAVSIM-v2. Each critique identifies the model's trajectory error and provides scene-grounded reasoning about the likely source of failure. In Fig.~\ref{fig:critique}(a), the base VLA fails to execute the commanded left turn, instead drifting right and continuing nearly straight through the intersection. The generated critique explicitly identifies this mismatch with the route command and highlights the available turning space and surrounding traffic as relevant context. In Fig.~\ref{fig:critique}(b), the base VLA predicts an excessively wide leftward trajectory in a constrained hotel drop-off area, failing to account for nearby parked vehicles and limited maneuvering space. The critique attributes this error to an overestimation of the available clearance.

\subsection{Implementation Details of Baselines and Ablations}
\label{app:implementation}

We provide implementation details for the training variants and baselines evaluated in Section~V. Unless otherwise specified, teacher and student use the same VLA backbone and parameter count as the pretrained base model. Distilled students are initialized from the base VLA, and privileged information is never required at inference.

\subsubsection{Privileged Teacher Training}
\label{app:teacher_training}

Both privileged teacher variants are initialized from the pretrained VLA $p_0$ and conditioned on $z=(\hat{\tau},c)$ for hard examples, selected using the mean training-set ADE of 2.5m as the failure threshold for WOD-E2E (for NAVSIM v1 we consider hard examples as those with PDMS of 85 and lower, and for NAVSIM v2 we consider hard examples as those with EPDMS of 80 and lower). The unregularized teacher minimizes the supervised trajectory objective in Eq.~\ref{eq:priv_teacher}.

For the information-bottlenecked teacher, we keep the reference policy $p_0$, corresponding to the pretrained base VLA, frozen throughout teacher training. We optimize a tractable teacher-forced surrogate of Eq.~\ref{eq:priv_bottleneck} that evaluates the token-wise KL along ground-truth trajectory prefixes $\tau^*_{<t}$:

\begin{equation}
\mathcal{L}_{\mathrm{IB}} =
\mathbb{E}_{\mathcal{D}_{\mathrm{hard}}}
\left[
\sum_{t=1}^{H}
D_{\mathrm{KL}}\left(
q_\phi(\cdot\mid x,z,\tau^*_{<t})
\,\|\,p_0(\cdot\mid x,\tau^*_{<t})
\right)
\right],
\end{equation}
where $H$ is the trajectory token length. The complete objective is
$\mathcal{L}_{T}^{\mathrm{IB}}
=\mathcal{L}_{\mathrm{priv}}+\beta\mathcal{L}_{\mathrm{IB}}$.
Both distributions are evaluated under identical trajectory prefixes, with privileged context provided only to the teacher. The two teacher variants otherwise share the same initialization, inputs, and training setup.

\subsubsection{Student Initialization and Distillation}
\label{app:student_training}

All students are initialized independently from the pretrained base VLA, rather than from the privileged teacher, to isolate improvements due to distillation from direct parameter inheritance. Unless otherwise specified, we use forward-KL knowledge distillation (KD) on hard examples and supervised trajectory training on easy examples, as defined in Eqs.~\ref{eq:student_hard_gt}--\ref{eq:student_total}. KD matches the teacher and student next-token distributions under ground-truth trajectory prefixes, with the teacher held fixed during student optimization.

\subsubsection{Continued Supervised Training and Unprivileged Self-Distillation}
\label{app:standard_baselines}

\noindent\textbf{Continued supervised fine-tuning (SFT).}
We initialize from the pretrained base VLA and continue optimizing the original supervised trajectory objective, without privileged context or distillation. For compute-matched comparisons, the additional optimization budget equals the combined teacher and student training budget of \algname{}.

\noindent\textbf{Unprivileged self-distillation.}
A frozen copy of the pretrained base VLA serves as the teacher, and an independently initialized copy serves as the student. Both receive only the standard observation $x$, and the student matches the teacher's token-level predictive distribution using forward-KL KD. This controls for improvements attributable to distillation without corrective privileged information.

\begin{table*}[t]
\caption{Comparison on the NAVSIM-v2 \texttt{navtest} split. EPDMS$^*$ denotes results computed with the original NAVSIM-v2 evaluation code before the human-behavior filtering fix, while EPDMS denotes the corrected official implementation. Our results use the corrected implementation; EPDMS results for our method are bolded.}
\label{tab:navsimv2}
\centering
\footnotesize
\setlength{\tabcolsep}{3.5pt}
\renewcommand{\arraystretch}{0.95}
\begin{tabular}{lcccccccccc>{\columncolor{teal!10}}c}
\toprule
Method
& NC $\uparrow$
& DAC $\uparrow$
& DDC $\uparrow$
& TLC $\uparrow$
& EP $\uparrow$
& TTC $\uparrow$
& LK $\uparrow$
& HC $\uparrow$
& EC $\uparrow$
& EPDMS$^*$ $\uparrow$
& EPDMS $\uparrow$ \\
\midrule
\multicolumn{12}{l}{\emph{E2E-based methods}} \\
TransFuser~\cite{chitta2022transfuser}
& 96.9 & 89.9 & 97.8 & 99.7 & 87.1 & 95.4 & 92.7 & 98.3 & 87.2 & 76.7 & -- \\
DiffusionDrive~\cite{liao2025diffusiondrive}
& 98.2 & 95.9 & 99.4 & 99.8 & 87.5 & 97.3 & 96.8 & 98.3 & 87.7 & -- & 84.5 \\
Hydra-MDP++~\cite{li2025hydra}
& 97.2 & 97.5 & 99.4 & 99.6 & 83.1 & 96.5 & 94.4 & 98.2 & 70.9 & 81.4 & -- \\
DriveSuprim~\cite{yao2026drivesuprim}
& 97.5 & 96.5 & 99.4 & 99.6 & 88.4 & 96.6 & 95.5 & 98.3 & 77.0 & 83.1 & -- \\
ARTEMIS~\cite{feng2025artemis}
& 98.3 & 95.1 & 98.6 & 99.8 & 81.5 & 97.4 & 96.5 & 98.3 & 98.3 & 83.1 & -- \\
DiffusionDriveV2~\cite{zou2025diffusiondrivev2}
& 97.7 & 96.6 & 99.2 & 99.8 & 88.9 & 97.2 & 96.0 & 97.8 & 91.0 & 85.5 & 87.5 \\

\midrule
\multicolumn{12}{l}{\emph{VLA-based methods}} \\
DriveWorld-VLA~\cite{liu2026driveworld}
& 98.6 & 99.1 & 99.6 & 99.8 & 87.4 & 97.9 & 97.0 & 97.8 & 78.6 & -- & 86.8 \\
DriveVLA-W0~\cite{li2026drivevla}
& 98.5 & 99.1 & 98.0 & 99.7 & 86.4 & 98.1 & 93.2 & 97.9 & 58.9 & -- & 86.1 \\
ReCogDrive~\cite{li2026recogdrive}
& 98.3 & 95.2 & 99.5 & 99.8 & 87.1 & 97.5 & 96.6 & 98.3 & 86.5 & -- & 83.6 \\
SGDrive~\cite{li2026sgdrive}
& 98.6 & 94.3 & 99.5 & 99.9 & 86.0 & 97.9 & 96.1 & 98.3 & 85.9 & -- & 86.2 \\

\midrule
\multicolumn{12}{l}{\emph{World-model-based methods}} \\
DriveLaW~\cite{xia2026drivelaw}
& 98.7 & 96.9 & 99.6 & 99.8 & 87.5 & 98.3 & 97.6 & 98.4 & 77.4 & -- & 88.6 \\
Latent-WAM~\cite{wang2026latent}
& 98.1 & 97.3 & 99.6 & 99.8 & 87.7 & 97.3 & 97.6 & 98.1 & 87.3 & -- & 89.3 \\
DriveFuture~\cite{hong2026drivefuture}
& 98.8 & 99.1 & 99.6 & 99.9 & 86.6 & 98.4 & 96.4 & 98.3 & 74.8 & 86.4 & 89.9 \\
SimWAM~\cite{zhao2026simwam}
& 98.6 & 98.0 & 99.7 & 99.9 & 87.5 & 98.4 & 97.9 & 98.3 & 84.4 & -- & 90.2 \\

\midrule
\multicolumn{12}{l}{\emph{Qwen3-VL-4B-Instruct}} \\
Qwen3 VL 4B VLA
& 98.8 & 95.6 & 99.5 & 99.8 & 85.8 & 98.1 & 97.1 & 98.4 & 88.2 & - & 87.8 \\
Continued SFT
& 98.8 & 95.7 & 99.6 & 99.8 & 86.1 & 98.0 & 97.1 & 98.4 & 87.7 & - & 87.9 \\
Privileged SD
& 98.8 & 95.7 & 99.6 & 99.8 & 86.1 & 98.1 & 96.9 & 98.4 & 87.9 & - & 88.0 \\
Privileged SD w/IB
& 98.8 & 98.4 & 99.6 & 99.8 & 86.1 & 98.0 & 97.6 & 98.4 & 87.8 & -- & \textbf{90.4} \\

\bottomrule
\end{tabular}
\vspace{-2mm}
\end{table*}

\subsubsection{Reasoning About Critique}
\label{app:reasoning_baseline}

In this baseline, the VLA is trained to autoregressively generate a critique before the target trajectory. On hard examples, the training sequence concatenates the generated critique $c$ and the ground-truth trajectory $\tau^*$, with objective
\begin{equation}
\begin{aligned}
\mathcal{L}_{\mathrm{reason}}
= -\mathbb{E}_{\mathcal{D}_{\mathrm{hard}}}
\big[
\log p_\theta(c\mid x)+\log p_\theta(\tau^*\mid x,c)
\big].
\end{aligned}
\end{equation}
At inference, the model generates both quantities sequentially:
\begin{equation}
\hat{c}\sim p_\theta(\cdot\mid x),
\qquad
\hat{\tau}\sim p_\theta(\cdot\mid x,\hat{c}).
\end{equation}
Unlike training-time critiques, the generated inference-time critique has no access to ground-truth trajectories or the model's eventual prediction error.

\subsubsection{Privileged Information Ablations}
\label{app:privilege_ablation}

For the ablations in Table~\ref{tab:feedback_ablation}, privileged teachers use the information-bottlenecked objective in Eq.~\ref{eq:priv_bottleneck} with $\beta=10$, and students use the same forward-KL KD procedure. Only the teacher's privileged context differs:

\begin{itemize}
    \item \textbf{Failed trajectory:}
    $z=\hat{\tau}$, containing the base model's incorrect prediction without accompanying feedback.

    \item \textbf{Future-trajectory description:}
    $z=d(\tau^*)$, where $d(\tau^*)$ is generated by overlaying the ground-truth future trajectory on the driving image and prompting the base VLM to describe the sequence of waypoint movements and resulting path. The description does not explicitly compare the target trajectory with the model's failed prediction.

    \item \textbf{Failed trajectory and critique:}
    $z=(\hat{\tau},c)$, where $c$ describes the prediction error, relevant scene evidence, and intended correction using the failed and ground-truth trajectories.
\end{itemize}

Together with the unprivileged self-distillation baseline, we designed these ablations in order to isolate the contribution of failure-specific corrective feedback from that of additional trajectory or language context.

\subsubsection{Distillation Algorithm and KL-Direction Ablations}
\label{app:distillation_ablations}

We evaluate knowledge distillation (KD) and on-policy self-distillation (OPSD)~\cite{zhao2026self} with forward and reverse KL divergence, using both unregularized and information-bottlenecked teachers. For bottlenecked teachers in Table~\ref{tab:val_distill_ablation} we set $\beta=10$, and for Table~\ref{tab:navsim} and Table~\ref{tab:navsimv2} we have $\beta=0.1$.

Let $D_{\mathrm{Fwd}}(Q,P)=D_{\mathrm{KL}}(Q\|P)$ and $D_{\mathrm{Rev}}(Q,P)=D_{\mathrm{KL}}(P\|Q)$, where $Q$ and $P$ denote teacher and student next-token distributions.

\noindent\textbf{Knowledge distillation (KD).}
For $d\in\{\mathrm{Fwd},\mathrm{Rev}\}$, teacher and student distributions are evaluated under ground-truth trajectory prefixes:
\begin{equation}
\begin{aligned}
&\mathcal{L}_{\mathrm{KD}}^{d}
=\\
&\mathbb{E}_{\mathcal{D}_{\mathrm{hard}}}
\left[
\sum_{t=1}^{H}
D_d\left(
q_{\phi,T}(\cdot\mid x,z,\tau^*_{<t}),
p_{\theta,T}(\cdot\mid x,\tau^*_{<t})
\right)
\right].
\end{aligned}
\end{equation}

\noindent\textbf{On-policy self-distillation (OPSD).}
Following~\cite{zhao2026self}, we sample trajectories $\tilde{\tau}\sim p_\theta(\cdot\mid x)$ from the current student and evaluate both distributions under the sampled prefixes:
\begin{equation}
\begin{aligned}
\mathcal{L}_{\mathrm{OPSD}}^{d}
=
\mathbb{E}_{\mathcal{D}_{\mathrm{hard}}}
\mathbb{E}_{\tilde{\tau}\sim p_\theta(\cdot\mid x)}
\bigg[
\sum_{t=1}^{|\tilde{\tau}|}
D_d\big(
&q_{\phi,T}(\cdot\mid x,z,\tilde{\tau}_{<t}),\\
&p_{\theta,T}(\cdot\mid x,\tilde{\tau}_{<t})
\big)
\bigg].
\end{aligned}
\end{equation}

The sampled prefixes determine where the token-level divergence is evaluated; the teacher remains fixed, and gradients are propagated through the student's predictive distribution. All four variants retain supervised trajectory training on easy examples.

\subsubsection{Iterative Failure Mining and Self-Distillation}
\label{app:iterative_distillation}

For the iterative experiments in Figure~6, we perform four cycles, re-mining failures and regenerating critiques at each cycle rather than reusing the original failure set.

Let $p^{(0)}$ denote the pretrained VLA and $p^{(k)}$ the unprivileged student after cycle $k$. We evaluate $p^{(k)}$ on the training set, reidentify hard examples using the PDMS-based criterion, and generate updated critiques:
\begin{equation}
c_i^{(k)}
=
C(x_i,\hat{\tau}_i^{(k)},\tau_i^*),
\end{equation}
with privileged context
$z_i^{(k)}=(\hat{\tau}_i^{(k)},c_i^{(k)})$.

Both the privileged teacher and student for cycle $k+1$ are initialized from $p^{(k)}$. The teacher is trained on the newly identified hard examples, either with or without the information bottleneck. The student then receives KD supervision on hard examples and ordinary supervised training on easy examples, producing $p^{(k+1)}$.

The continued-SFT baseline receives an optimization budget matched to the combined teacher and student training compute at each cycle.

\subsection{Evaluations on NAVSIM v2}
\label{app:navsim_v2}

We additionally evaluate \algname{} on NAVSIM v2 to examine whether the improvements observed on NAVSIM v1 extend to the updated benchmark and a larger VLA backbone. Unlike NAVSIM v1, which reports the PDM Score (PDMS), NAVSIM v2 uses the extended PDM Score (EPDMS), incorporating additional measures of driving rule compliance and trajectory quality. In addition to collision avoidance, drivable area compliance, ego progress, and time-to-collision, the evaluation reports driving direction compliance (DDC), traffic light compliance (TLC), lane keeping (LK), human comfort (HC), and ego comfort (EC). We evaluate on the \texttt{navtest} split using the corrected official NAVSIM-v2 evaluation implementation. 

\noindent\textbf{Experimental setup.} We train a Qwen3-VL-4B-Instruct backbone as a driving VLA on the NAVSIM-v2 training data, using the same trajectory prediction formulation as in the main experiments. Starting from this pretrained VLA, we apply the failure-mining and our critique-privileged self-distillation procedure. Specifically, we generate trajectory predictions on the training examples and select hard examples as those with EPDMS $\leq 80$. For these examples, we generate corrective critiques conditioned on the driving scene, the model's failed prediction, and the ground-truth trajectory. The resulting failed trajectory and critique form the privileged context used to train a same-capacity teacher initialized from the base VLA.

Under our framework \algname, we then distill the privileged teacher into an unprivileged student that receives only the original driving observations. As in the main experiments, student training uses standard forward-KL knowledge distillation (KD) on the ground-truth trajectory tokens for hard examples, while easy examples retain the supervised trajectory objective. We evaluate both privileged self-distillation without teacher regularization and the information-bottlenecked variant. The bottleneck regularizes the teacher toward the original unprivileged VLA to limit its dependence on training-only corrective information. All variants retain the same backbone capacity and deployment-time inputs; neither the failed trajectory nor the critique is required at inference.

\noindent\textbf{Results.} Table~\ref{tab:navsimv2} compares \algname's models against the pretrained VLA, continued SFT, and previously reported NAVSIM-v2 methods. Compute-matched continued SFT improves marginally over the pretrained VLA and critique-privileged self-distillation provides another marginal improvement. Incorporating the information bottleneck yields the strongest aggregate EPDMS among our variants.

Overall, the NAVSIM-v2 results extend the findings of the main experiments to a larger VLA backbone and an evaluation with a broader set of planning criteria. In particular, \algname improves over continued supervised training while preserving the original deployment-time interface, and the information bottleneck remains beneficial for transferring corrective supervision to an unprivileged student.

\end{document}